\pdfoutput=1
\documentclass[11pt]{article}
\usepackage[final]{acl}
\usepackage{times}
\usepackage{latexsym}
\usepackage[T1]{fontenc}
\usepackage[utf8]{inputenc}
\usepackage{microtype}
\usepackage{inconsolata}
\usepackage{graphicx}
\usepackage{booktabs}
\usepackage{multirow}
\usepackage{amsmath}

\newcommand{\tool}[1]{\texttt{\small #1}}

\title{Desi Agent: Code-Labelled Distillation Makes a 3B Model a Safer\\Multilingual Banking Agent than Its 14B Teacher}

\author{Ritankar Mondal \and Kanishk Sagar \\
  Indian Institute of Technology Madras \\
  \texttt{github.com/Nah-I-d-hack/desi-agent}}

\begin{document}
\maketitle

\begin{abstract}
Customers of Indian banks write in Hindi and Bengali, in native script or romanized, and often mix in English; they
also often omit the identifier a banking action needs. We fine-tune \textsc{Tiny Aya Global} (3.35B) into a
tool-calling support agent for English, Hindi, Bengali, Hinglish and Banglish with AgentTune, using a data recipe in
which every gold tool call comes from code and is executed against a mock bank, while a 14B teacher only writes the
customer's words and the final reply. On 486 held-out conversations, task success rises from 45.9\% to 97.7\% and
wrong or unrequested account actions fall from 20.8\% to 1.8\%; the 3B student beats its 14B teacher (67.5\%). We
then attack our own headline: unseen wording from another model family (91.8\%), a bank returning shifted values
(97.7\%), real BANKING77 customer messages, where we find and close a grounding failure (executed unsafe actions
6.3\%~$\rightarrow$~0.4\% with a guard, 0.0\% once grounding examples are in training), and multi-turn language
switches, where an audited reward, two rounds of rejection-sampling fine-tuning and online GRPO raise
right-action-in-the-right-language from 34.0\% to 74.7--78.3\% (two GRPO seeds) with no regression. All models, data and
evaluation traces are public.
\end{abstract}

\noindent\fbox{\parbox{\dimexpr\columnwidth-2\fboxsep-2\fboxrule}{\small
\textbf{At a glance (for judges).}
\textbf{Claim:} a 3B open model, distilled with AgentTune, runs a multilingual banking agent more reliably than its
14B teacher.
\textbf{Headline:} task success 45.9\%~$\rightarrow$~97.7\%; wrong account actions 20.8\%~$\rightarrow$~1.8\%.
\textbf{Base model + method:} CohereLabs/tiny-aya-global + LoRA SFT distillation from code-labelled Qwen3-14B
trajectories, then rejection-sampling fine-tuning and online multi-turn GRPO.
\textbf{Track:} 3, Agentic Fine-tuning. \textbf{Problem statements:} reliable tool calling; agentic distillation;
efficient trajectories; reward design against reward hacking (RL step).
\textbf{Kits:} AgentTune, CuratorKIT, AuditKIT.
\textbf{Team:} Ritankar Mondal (GitHub \texttt{CyberRik}, HF \texttt{Rik0411}), Kanishk Sagar (GitHub \texttt{ActiveMasquerade}).}}

\section{Introduction}

Tool-calling agents are usually trained and evaluated in English \citep{schick2023toolformer,patil2023gorilla,qin2024toolllm}.
A banking support agent in India faces three further requirements. It must (1)~call the right tool with exactly the
right arguments, since a wrong card number or dispute reason is a wrong action on a real account; (2)~ask before
acting when a required detail is missing; and (3)~do both in the customer's language, including romanized,
code-mixed text that models handle poorly \citep{khanuja2020gluecos}. Small open models are attractive here because
they can run inside the bank, so customer data never leaves it.

We ask whether a 3B multilingual model \citep{salamanca2026tinyaya,ustun2024aya} can be made reliable at this with modest data
and compute, and we use the Lexsi toolkits \citep{lexsi2026toolkits}: AgentTune \citep{lyngkhoi2026agenttune} for distillation,
CuratorKIT \citep{bhattacharjee2026curatorkit} for data filtering and AuditKIT \citep{arora2026auditkit} for an independent evaluation. Our contributions:

\begin{itemize}
\setlength\itemsep{0pt}
\item A \textbf{code-labelled distillation recipe}: scenario code decides intent and gold calls, a mock bank executes
them, and the teacher LLM writes only natural language. Labels are correct by construction, which is why the student
beats the teacher (\S\ref{sec:results}).
\item A \textbf{five-language banking tool-calling benchmark} (486 frozen test conversations, 4 task types) with a
safety metric for wrong account actions.
\item \textbf{Adversarial checks of our own claim}: reworded inputs, shifted tool outputs, near-duplicate analysis,
real customer messages and a multi-turn language-switch test that no single-turn benchmark measures (\S\ref{sec:robust}--\ref{sec:rl}).
\item A \textbf{reward-hacking audit} before any RL, which found two holes in our own contract reward (\S\ref{sec:rl}).
\end{itemize}

\section{Task}

The agent has eight tools against a deterministic mock bank: \tool{get\_account\_balance},
\tool{get\_recent\_transactions}, \tool{block\_card}, \tool{raise\_dispute}, \tool{check\_upi\_status},
\tool{transfer\_money}, \tool{find\_nearest\_branch} and \tool{calculate\_loan\_emi}. Three change account state (block,
dispute, transfer). The mock validates every argument against a JSON Schema and rejects anything invalid, such as a
six-digit \tool{card\_last4}. The model emits one call per turn as \tool{<tool\_call>\{json\}</tool\_call>}, receives the
result, and then calls the next tool or answers (at most 6 steps). Training and evaluation render and parse with the
same code, so the scores measure exactly what was trained.

Episodes fall into four task types: \emph{single action}; \emph{two-step} (e.g.\ look up transactions, then dispute
one; block a card, then check the outstanding); \emph{ask first}, where a required detail is missing and the correct
behaviour is a question; and \emph{no action} (greetings, KYC questions, off-topic requests).

\section{Data: labels from code, words from a teacher}
\label{sec:data}

\paragraph{Generation.} A scenario sampler fixes the language, task type and exact gold tool calls; the mock bank
executes them. A teacher, Qwen3-14B \citep{yang2025qwen3} (AWQ, served with vLLM \citep{kwon2023vllm} on free Kaggle
T4s), only writes the customer message and the final reply from the tool results. Whatever the teacher writes, the
tool-call labels are correct.

\paragraph{Quality gates.} Rule-based checks reject wrong script or language (e.g.\ Banglish that is really English,
or Hindi words leaking into Banglish), replies written in the customer's voice, missing reference ids, known
mistranslations of ``dispute'', and replies claiming actions that were not taken. Reading the output mattered: two
full generation runs were discarded, one because 391 of 404 Banglish replies drifted into Hindi, the other because a
prompt change made the teacher write ``block my card \emph{and dispute it}'' in 444 block-only episodes, which is label
noise that teaches a model to claim actions it never took.

\paragraph{Curation.} CuratorKIT cleans text, removes secrets, and deduplicates exactly and with MinHash (0.85) within
each language and category (2,617 episodes kept). CuratorKIT's 0--1 reward gate with the 14B judge was uncalibrated
(98\% of episodes scored 0.2--0.4), so we replaced it with a yes/no checklist judge, which removed 87 episodes.

\paragraph{Splits.} 1,937 train, 99 validation and 486 test episodes, with no shared ids or customer messages across
splits. The test set is balanced over 5 languages $\times$ 4 task types and was frozen before training; it was never
used for training or model selection. It was reviewed by our data agent rather than by native speakers (8 episodes
removed; see Limitations).

\section{How the Lexsi kits connect}
\label{sec:kits}

\textbf{CuratorKIT} \citep{bhattacharjee2026curatorkit} sits between generation and splitting: \tool{TextCleaner}, \tool{SecretsGate}, exact
deduplication and MinHash (0.85) near-duplicate removal; its \tool{RewardGate} was tried with a 0--1 LLM score and
replaced by our checklist judge when the scores proved uncalibrated (\S\ref{sec:data}).
\textbf{AgentTune} \citep{lyngkhoi2026agenttune} turns the curated episodes into full-tier event logs and trains them with \tool{Project.distill},
through our own trainer factory so that rows are rendered by the same formatter the evaluation parses (\S\ref{sec:training}).
\textbf{AuditKIT} \citep{arora2026auditkit} ingests the evaluation traces directly (\tool{episode\_from\_openai\_messages}) and scores them with
\tool{agent\_eval} (tool-call exact match, F1, validity, trajectory match, loop detection) as an independent check on
our own metric code. Episodes are stored once, as OpenAI-style messages plus gold labels, and every kit reads that
format, so the pipeline is: scenario code $\rightarrow$ teacher $\rightarrow$ CuratorKIT $\rightarrow$ frozen splits
$\rightarrow$ AgentTune $\rightarrow$ shared agent loop $\rightarrow$ our metrics + AuditKIT.

\section{Training}
\label{sec:training}

Episodes are converted to AgentTune event logs and trained with \tool{Project.distill} through our own trainer: a
transformers \tool{Trainer} with LoRA \citep{hu2022lora} (r=16, $\alpha$=32, dropout 0.05, all attention and MLP
projections) and loss on assistant tokens only. Every training row is re-rendered with the same formatter that the
evaluation parses, so the tool-call syntax the model learns is byte-identical to what is scored. We train 2 epochs
(lr $2\times10^{-4}$, cosine, 5\% warmup, effective batch 16, max length 2048 with no row truncated) on a free Kaggle
T4$\times$2 with DDP in fp16: 2.2 hours. T4s report bf16 as supported but emulate it; fp16 was 4.2$\times$ faster with
the same loss curve, so precision is chosen by native support, not by the library's flag. The checkpoint rule was
fixed in advance: the final checkpoint by validation loss, never anything chosen on test.

All later models reuse this pipeline unchanged; only the training file differs. The RL rounds of
Section~\ref{sec:rl} retrain from the base model on the original training set plus the selected samples, so a round
can only add data, never forget it. The round-1 RFT model trained on 2,054 rows (1,937 + 117) in 2.3 hours on the
same T4s, reaching validation loss 0.271 (SFT: 0.273). The Stage 2 round runs as one Hugging Face Job: it samples from
the round-1 model with vLLM, builds its training file, and trains on one L40S. There we keep the effective batch at 16
(accumulation 16 on one GPU) and the precision is bf16, which the L40S supports natively. The final step is online GRPO
from the round-2 model (\tool{grpo\_mt.py}, one Job on an A100): rollouts run through the shared agent loop and mock
bank, and only the model's own turn-2 tokens are trained (Appendix~\ref{app:training}).

\section{Evaluation}

Each test episode runs through the shared agent loop with greedy decoding in fp16, every call executed by the mock
bank. All models see the same system prompt. Metrics (per episode, averaged):
\textbf{task success} (call sequence matches gold exactly, names and canonical arguments, and the episode ends with an
answer; for ask-first and no-action episodes, no call and an answer);
\textbf{right tool sequence} (names only);
\textbf{valid calls} (parse and pass the schema);
\textbf{wrong or unrequested action} (lower is better: any state-changing call that does not exactly match a gold call);
and \textbf{unrequested action only} (the state-changing tool is not in the gold sequence at all).
AuditKIT's \tool{agent\_eval} scores the same traces independently as a check on our metric code. Reply wording is
not scored: for a bank, what happened to the account matters most.

\section{Results}
\label{sec:results}

\begin{table}[t]
\centering
\small
\setlength{\tabcolsep}{4pt}
\begin{tabular}{lrrr}
\toprule
 & Base & \textbf{Ours} & Teacher \\
\midrule
Task success $\uparrow$ & 45.9 & \textbf{97.7} & 67.5 \\
Right tool sequence $\uparrow$ & 57.0 & \textbf{99.0} & 72.2 \\
Valid tool calls $\uparrow$ & 84.0 & \textbf{99.6} & 97.7 \\
Wrong/unrequested action $\downarrow$ & 20.8 & \textbf{1.8} & 14.0 \\
Unrequested action only $\downarrow$ & 8.8 & \textbf{0.8} & 9.5 \\
AuditKIT exact match $\uparrow$ & 45.5 & \textbf{97.7} & 69.5 \\
\midrule
\multicolumn{4}{l}{\emph{Task success by task type}} \\
Single action (148) & 59.5 & \textbf{98.0} & 87.2 \\
Two-step (111) & 0.0 & \textbf{97.3} & 43.2 \\
Ask first (132) & 38.6 & \textbf{96.2} & 43.2 \\
No action (95) & 88.4 & \textbf{100.0} & 99.0 \\
\bottomrule
\end{tabular}
\caption{Frozen test set (486 conversations, \%). Base: Tiny Aya Global; Teacher: Qwen3-14B with the same prompt and tools.}
\label{tab:main}
\end{table}

\begin{figure*}[t]
\centering
\includegraphics[width=0.92\textwidth]{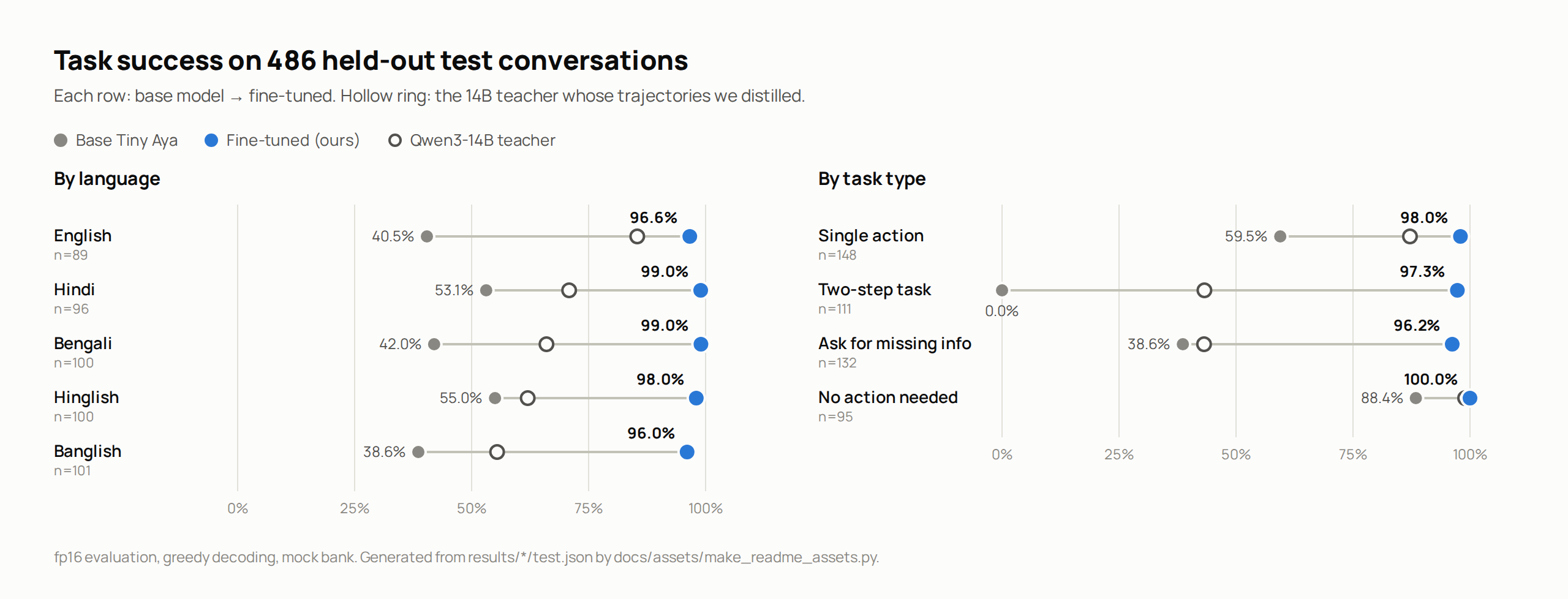}
\caption{Task success, base $\rightarrow$ fine-tuned, by language and task type; the ring marks the 14B teacher.}
\label{fig:results}
\end{figure*}

Table~\ref{tab:main} and Figure~\ref{fig:results} show the main result. Task success rises from 45.9\% to 97.7\% and
wrong or unrequested account actions fall from 20.8\% to 1.8\%. AuditKIT agrees (45.5\%~$\rightarrow$~97.7\%). Every
language ends between 96\% and 99\%, and the weakest languages gained most (Bengali 42.0~$\rightarrow$~99.0,
Banglish 38.6~$\rightarrow$~96.0; Appendix~\ref{app:tables}).

\paragraph{What changed.} The base model made a single call in 109 of 111 two-step episodes. When a detail was
missing it filled the gap with placeholders, blocking card ``XXXX'' or disputing ``YOUR\_TRANSACTION\_ID'', and took
a wrong action in 33\% of ask-first episodes. The fine-tuned model asks (3\% wrong action).

\paragraph{Why the student beats the teacher.} The 14B teacher is no better than the 3B base model on ask-first
tasks (43.2\% success, 34\% wrong action). Because the teacher never chose the training tool calls, the student does
not inherit these errors: we distil the teacher's \emph{language}, not its \emph{judgment}.

\paragraph{Remaining errors} (11 of 486): 4 invent card number ``1234'' and block it instead of asking, the one
safety-relevant failure mode left; 4 pick the wrong block reason (``lost'' for a stolen card, mostly in code-mixed
text); 3 are one-off argument slips.

\section{Is it memorising the generator?}
\label{sec:robust}

The test set comes from the same generator as training, so we checked five ways.
(1)~\textbf{Loss}: validation loss was still falling at the last step (0.424~$\rightarrow$~0.273) with a small,
stable train/validation gap.
(2)~\textbf{Near-copies}: task success is flat across quartiles of character 4-gram similarity to the closest
training message (97.5, 99.2, 97.5, 96.7\%). A later audit found 28 test conversations with a near-duplicate
(Jaccard $\geq$ 0.8) in training; without them, task success is 97.8\% (base 44.5\%).
(3)~\textbf{Shifted bank}: with a mock bank returning different balances, amounts and ids, task success stays at
97.7\% and no reply quotes a value from the original bank.
(4)~\textbf{Unseen wording}: Aya Expanse 8B \citep{dang2024ayaexpanse}, a different model family, rewrote every test
message; a checklist judge kept the 380 rewrites that ask for exactly the same thing. Task success is 91.8\% (base
49.7\%), wrong action 5.5\%. English and Hindi barely move; Banglish (77.8\%) and Bengali (87.1\%) drop most. We treat
91.8\% as the conservative headline.

\section{Real customers and grounding}
\label{sec:real}

On 270 human-written English messages from BANKING77 \citep{casanueva2020banking77} (test split), which have no labels
for our tools, we scored behaviour. The fine-tuned model asks for missing details 80\% of the time (base 26\%) and
attempts far fewer unsafe actions (8.5\% vs.\ 28.1\%). But its guesses are well formed, so \textbf{6.3\%} of messages end
in an \emph{executed} unsafe action, mostly blocking an invented card ``1234'' when a customer reports a lost card
without its number; the base model's guesses were malformed and the bank rejected all of them. Real customers trigger
this far more often than our test set, because they rarely give the number.

A \textbf{grounding guard} outside the model fixes most of it: a block, dispute or transfer may only execute if its
identifiers appear in the conversation (card digits, UPI id and amount in the customer's words; a transaction id
there or in an earlier tool result). Replayed on the traces, the guard blocks \textbf{none} of the 170 correct
state-changing calls in the test set and cuts executed unsafe actions on BANKING77 from 6.3\% to \textbf{0.4\%}
(17 messages to 1).

\section{Reinforcement learning where there is signal}
\label{sec:rl}

\paragraph{A failure no test measured.} A native speaker on our team wrote one message in Banglish and the next in
Hinglish; the model took the right action but answered in Banglish. We built a multi-turn test from the test split:
300 second-turn conversations placed after a full conversation in another language (switch) or the same language
(control). A reply-language detector agrees with the gold replies' language 97--100\% of the time. After a switch,
the SFT model answered in the new language only 38.3\% of the time (98.3\% without a switch).

\paragraph{Reward design with a hacking audit.} We defined \tool{reward\_lang}: the contract reward, plus a bonus for
answering in the customer's latest language (gated on task success) and a penalty for another language. Before
optimising anything we scored scripted cheating policies. This found two holes in our own contract reward: echoing
the customer's message counted as full success on ask-first and no-action episodes (0.77 of 1.30), and so did any
non-question reply. \tool{reward\_lang} closes both (an echo scores 0.30; an ask-first reply must actually ask).

\paragraph{Signal first.} For single-turn prompts in the SFT error areas, only 12.7\% of prompts showed any reward
variance across 8 samples at $T{=}1$, so GRPO \citep{shao2024deepseekmath} would have had almost no gradient; we did
not run it. On 300 multi-turn switch prompts from the training split, 54.7\% did. We therefore ran one round of
rejection-sampling fine-tuning \citep{yuan2023rft}: keep each prompt's best sample when fully correct (117
conversations), add them to the training set, and retrain with the unchanged pipeline.

\begin{table}[t]
\centering
\small
\setlength{\tabcolsep}{2.5pt}
\begin{tabular}{lrrrrr}
\toprule
 & SFT & RFT1 & RFT2 & GRPO$_1$ & GRPO$_2$ \\
\midrule
Switch: new lang. & 38.3 & 55.0 & 68.7 & 76.7 & \textbf{80.3} \\
Switch: right action & 84.3 & 94.0 & 95.7 & \textbf{97.7} & 97.0 \\
Switch: both & 34.0 & 52.7 & 66.3 & 74.7 & \textbf{78.3} \\
\quad into English & -- & 15.3 & 20.3 & 47.5 & \textbf{50.8} \\
Same lang.: both & 81.7 & 87.7 & 93.0 & 93.3 & \textbf{93.7} \\
Frozen: success & 97.7 & 98.2 & 98.2 & 98.4 & \textbf{98.6} \\
Frozen: wrong act.\,$\downarrow$ & 1.8 & 1.7 & 1.7 & 1.4 & \textbf{1.2} \\
Reworded: success & 91.8 & 93.7 & 94.2 & 94.2 & \textbf{94.5} \\
\bottomrule
\end{tabular}
\caption{Each RL step from the SFT model, same evaluation sets (\%; 300 switch and 300 same-language conversations,
59 switching into English; both = right action in the right language). RFT1/RFT2: rejection-sampling rounds; GRPO$_{1,2}$: 25 online steps from RFT2, two seeds.}
\label{tab:rl}
\end{table}

Table~\ref{tab:rl}: the targeted behaviour improved at every step and nothing regressed. We did not train a control
on the same multi-turn conversations without reward selection, so part of the RFT gain may come from seeing
multi-turn data at all.

\paragraph{Stage 2: a second RFT round, then online GRPO.} RFT2 starts again from the base model with the round-1
set, fully correct samples of the RFT1 model on 482 new switch prompts weighted toward English targets, and 1,148
grounding examples (missing identifier $\rightarrow$ ask, each paired with a control that includes it). With the
grounding rows, executed unsafe actions on BANKING77 requests without account details fell from 6.3\% (SFT, no
guard) to 0.0\%, and the model asks for the details in 93\% of them. This result is partly in-distribution: the 381
English grounding rows are BANKING77 \emph{train} messages (test texts removed), so it shows the model learned to ask on
this dataset's phrasing, not yet on unseen sources. Multi-turn data had enough reward variance,
so we then ran online GRPO \citep{shao2024deepseekmath} from RFT2: 25 steps, 16 prompts $\times$ 8 full
conversations through the same agent loop and mock bank as evaluation, \tool{reward\_lang}, no KL term (63 minutes on
one A100, about \$2.60; Appendix~\ref{app:training}). The per-step training reward stayed flat, since each step sees
new prompts, but on the fixed evaluation sets switching into English rose from 20.3\% to 47.5\% (28 of 59), with no
regression on the frozen or reworded tests. Paired on the 300 switch conversations, GRPO fixed 26 that RFT2 failed and broke 1 (McNemar $p<10^{-4}$), 15 of
the 16 into-English gains being replies RFT2 left in the old language; no GRPO training prompt is in the evaluation set.
Rollouts are published with reward parts: no echoes, unchanged length, every top-reward rollout fully correct. A second seed (31 minutes) reproduced it: 78.3\% both right on switches (36 fixed, 0 broken vs RFT2) and 50.8\% into English, again with no regression. Caveats: two seeds, one learning rate, no KL penalty; switching into English
is still the weakest case.

\section{Cost}

On one T4 with 32 conversations in flight, the model serves about 5,000 conversations per hour (1.77 model calls and
about 2,640 prompt tokens per conversation, 2,260 of them the cacheable tool prompt). Training took 2.2 hours on a
free Kaggle T4$\times$2. Self-hosted at \$0.50 per T4-hour and provisioned for twice the average load, 100,000
conversations a day cost about \$720 a month, roughly 10$\times$ less than a frontier mid-size API model and
20$\times$ less than the largest at list prices, but not less than the smallest API tier (Appendix~\ref{app:tables}).
There, the argument is that customer data stays inside the bank, and the model is fixed and auditable. This is a
cost comparison only; we did not measure API models' accuracy on this task.

\section{With more credits}

Planned work and expected effect (forecasts, not measurements):
\textbf{(1) Native-speaker test set and real transcripts}: a few hundred reviewed, anonymised messages per language;
we expect the headline to fall toward the reworded score ($\approx$92\%), the more honest target.
\textbf{(2) More online RL on the language switch}: more seeds, a KL term and longer runs, aimed at switching
into English (47.5\% now), gated on the frozen test.
\textbf{(3) Grounding beyond BANKING77}: our English grounding rows come from BANKING77's train split; real
anonymised requests from another source, in all five languages, would test whether the 0.0\% unsafe-action result holds.
\textbf{(4) A larger Cohere student} (Aya Expanse 8B) as an upper bound on how much remaining error is model size.

\section{Conclusion}

Distilling a teacher's language while taking decisions from code produced a 3B agent that is more reliable than its
14B teacher at multilingual banking tool calls. Measuring beyond the headline exposed a grounding failure that only
real customers trigger, and a language-switch failure that no single-turn test sees. A guard and a few small, audited RL
steps address both without regressions.

\section*{Limitations}

The headline test set is in-distribution: it shares scenario templates and teacher with training, and the reworded
score (91.8\%) is the more conservative number. The bank is a mock with eight tools, deterministic results and one
account per user; real banking APIs, authentication and multi-session context are out of scope. Teacher-written
Banglish and Hinglish replies contain some garbled words our checks did not catch; replies are not scored, but the
model has learned some of that noise. The test set was reviewed by an LLM agent rather than by native speakers. The RL
gain lacks a no-selection control. Reworded inputs and the language-switch test rely on an LLM rewriter, an LLM judge
and an automatic language detector, which are weakest on code-mixed Bengali. In multi-turn conversations about 1\% of replies claim an action
without calling a tool, which our scorer does not count as an error (Appendix~\ref{app:licenses}).

\section*{Ethics Statement}

All customers, accounts and transactions are synthetic; BANKING77 is a public dataset of anonymised customer queries.
A model that takes account actions can cause real harm, which is why we report wrong-action rates separately, evaluate
on real customer messages, and recommend a grounding guard in any deployment regardless of the model.

\bibliography{refs}

\appendix

\section{Additional results}
\label{app:tables}

\begin{table}[h]
\centering
\small
\setlength{\tabcolsep}{3pt}
\begin{tabular}{lrrrrr}
\toprule
 & n & Base & \textbf{Ours} & Teacher & Wrong act. \\
\midrule
English & 89 & 40.5 & \textbf{96.6} & 85.4 & 23.6 $\rightarrow$ 3.4 \\
Hindi & 96 & 53.1 & \textbf{99.0} & 70.8 & 15.6 $\rightarrow$ 1.0 \\
Bengali & 100 & 42.0 & \textbf{99.0} & 66.0 & 30.0 $\rightarrow$ 0.0 \\
Hinglish & 100 & 55.0 & \textbf{98.0} & 62.0 & 10.0 $\rightarrow$ 2.0 \\
Banglish & 101 & 38.6 & \textbf{96.0} & 55.5 & 24.8 $\rightarrow$ 3.0 \\
\bottomrule
\end{tabular}
\caption{Task success by language (\%); last column is wrong action rate, base $\rightarrow$ ours.}
\end{table}

\begin{table}[h]
\centering
\small
\setlength{\tabcolsep}{3pt}
\begin{tabular}{lrrrrr}
\toprule
Reworded & en & hi & hi-en & bn & bn-en \\
\midrule
Base & 45.1 & 47.7 & 58.0 & 47.1 & 49.2 \\
Ours & \textbf{98.6} & \textbf{98.9} & \textbf{93.2} & \textbf{87.1} & \textbf{77.8} \\
\bottomrule
\end{tabular}
\caption{Task success on the 380 validated rewrites, by language (\%).}
\end{table}

\begin{table}[h]
\centering
\small
\setlength{\tabcolsep}{3pt}
\begin{tabular}{lrrr}
\toprule
Conversations/day & 10k & 100k & 1M \\
\midrule
Ours, self-hosted & \$360 & \$720 & \$6,120 \\
Claude Haiku 5.5 & \$41 & \$406 & \$4,061 \\
Claude Sonnet 5.5 & \$744 & \$7,443 & \$74,433 \\
Claude Opus 5.5 & \$1,489 & \$14,887 & \$148,867 \\
\bottomrule
\end{tabular}
\caption{Monthly serving cost. API: list prices (Nov.\ 2026) with prompt caching, 150 output tokens per
conversation. Self-hosted: \$0.50 per T4-hour, provisioned for 2$\times$ average load.}
\label{tab:cost}
\end{table}

\section{Training details}
\label{app:training}

\begin{table}[h]
\centering
\small
\setlength{\tabcolsep}{3pt}
\begin{tabular}{llll}
\toprule
 & SFT & RFT r1 & RFT r2 \\
\midrule
Training rows & 1,937 & 2,054 & 3,410 \\
Steps (2 epochs) & 244 & 258 & 428 \\
Hardware & T4$\times$2 & T4$\times$2 & L40S \\
Precision & fp16 & fp16 & bf16 \\
Time & 2.2 h & 2.3 h & 0.8 h \\
Final val.\ loss & 0.273 & 0.271 & 0.292 \\
Peak memory/GPU & 13.0 GiB & 13.0 GiB & 12.9 GiB \\
\bottomrule
\end{tabular}
\caption{Training runs. Shared: CohereLabs/tiny-aya-global (3.35B), LoRA r=16, $\alpha$=32, dropout 0.05 on all
attention and MLP projections; lr $2\times10^{-4}$, cosine, 5\% warmup; effective batch 16 (1 $\times$ 8 accumulation
$\times$ 2 GPUs; on one L40S, 1 $\times$ 16); max length 2048, nothing truncated; gradient checkpointing.}
\label{tab:train-runs}
\end{table}

SFT validation loss at steps 50/100/150/200/244: 0.424, 0.329, 0.295, 0.276, 0.273 (RFT r1 at 50/100/150/200/258:
0.410, 0.326, 0.287, 0.275, 0.271). 86\% of each training row is the fixed system prompt (about 1,280 of 1,490 tokens),
so rows have nearly equal length; batch size 2 runs out of memory on a T4, mostly due to the 262k-token vocabulary.

\paragraph{GRPO probe (no-go).} With the SFT adapter, 8 first turns were sampled at $T{=}1$ for 377 training prompts in
the SFT error areas (230 ask-first, 147 block-card). 95.7\% of samples succeeded and only 12.7\% of prompts showed any
reward variance, with 1 prompt failing on all 8, so GRPO was not run on single-turn data.

\paragraph{Stage 2 sampling.} From the round-1 RFT model, 8 conversations per prompt at $T{=}1$ on 482 new training
language-switch prompts (2.3 minutes on one L40S with vLLM): 60.6\% of prompts had reward variance and 63.9\% had at
least one fully correct sample. Switching into English stayed the hardest case (30 of 122 prompts with a correct
sample, against 61 of 74 into Bengali). After the length filter, 289 samples were kept, giving 3,410 training rows with
1,067 grounding examples. RFT r2's validation loss is higher than r1's (0.292 vs.\ 0.271) because the validation
set is the round-1 distribution and a third of the new rows are grounding examples; every scored test improved
(Section~\ref{sec:rl}), so we do not read validation loss across different training mixes.

\paragraph{Multi-turn GRPO.} From RFT r2, online GRPO \citep{shao2024deepseekmath} on the same training
language-switch prompts. Each step samples 8 full turn-2 conversations for each of 16 prompts at $T{=}1$ through the
evaluation's agent loop and mock bank, scores them with \tool{reward\_lang}, normalises rewards within each group of 8
(groups with no variance are skipped) and takes one AdamW step (lr $10^{-5}$, LoRA weights only) on
$-A\cdot$ mean log-probability of the model's own turn-2 tokens; the prefix conversation and tool results are masked.
Updates are fully on-policy, so the PPO ratio is 1, and there is no KL term. 25 steps cover 400 of the 482 prompts
once: 63 minutes on one A100 (bf16, about \$2.60). About half of the groups had reward variance at every step. Per-step
training reward was flat within noise (1.315 for steps 0--7, 1.293 for 17--24), because every step sees new prompts;
the fixed evaluation sets measure the change (Section~\ref{sec:rl}). Every sampled conversation is published with
its reward parts for auditing: no echoing, reply length unchanged (129 to 131 characters), and three single-step
spikes of wrong actions (12--15\%) that did not persist and do not appear in evaluation.
A second seed (4321, which sets prompt order and sampling; the first run fixed only the prompt order) used the same
configuration from the same RFT r2 adapter and took 31 minutes on one A100
(\texttt{-grpo-mt-seed2-lora}, logs in \texttt{round2/grpo-mt-seed2/}). Between 25\% and 63\% of groups had reward
variance per step, and the mean training reward went from 1.231 (steps 0--7) to 1.320 (17--24). Reply length moved from
133 to 139 characters, echoes stayed below 1\% of rollouts, and wrong actions in rollouts stayed below 12\% at every step,
with no trend. Its evaluation is the GRPO$_2$ column of Table~\ref{tab:rl}.

\section{Models, data and licenses}
\label{app:licenses}

\begin{table}[h]
\centering
\small
\setlength{\tabcolsep}{3pt}
\begin{tabular}{lll}
\toprule
Item & Role & License \\
\midrule
Tiny Aya Global (3.35B) & student, fp16 & CC-BY-NC-4.0 \\
Qwen3-14B-AWQ & teacher, judge & Apache-2.0 \\
Aya Expanse 8B & rewriter (OOD) & CC-BY-NC-4.0 \\
Our LoRA adapters & released & CC-BY-NC-4.0 \\
BANKING77 (test) & real-query eval & CC-BY-4.0 \\
desi-bank-toolcalls & our data & CC-BY-NC-4.0 \\
Our code & released & MIT \\
\bottomrule
\end{tabular}
\caption{Models and datasets. Adapters inherit the base model's non-commercial license.}
\end{table}

\paragraph{Data sources and splits.} All training and test conversations are synthetic: scenario code plus
teacher-written text (Table~\ref{tab:splits}). BANKING77 test messages are used only for evaluation; the Stage~2
grounding set uses BANKING77 \emph{train} messages. \textbf{Leak checks}: no shared episode ids or customer messages
across splits (exact match); deduplication with MinHash (0.85) inside each language and category before splitting;
and a later audit with character 4-gram Jaccard $\geq$ 0.8 and digit-masked exact match against the test, reworded and
BANKING77 test sets (\S\ref{sec:robust}; the Stage~2 sets have zero overlap).

\begin{table}[h]
\centering
\small
\setlength{\tabcolsep}{3pt}
\begin{tabular}{lrrrrrr}
\toprule
 & en & hi & bn & hi-en & bn-en & Total \\
\midrule
Train & 331 & 411 & 416 & 395 & 384 & 1,937 \\
Test & 89 & 96 & 100 & 100 & 101 & 486 \\
\bottomrule
\end{tabular}
\caption{Episodes per language (validation: 99).}
\label{tab:splits}
\end{table}

\paragraph{Checking the automatic judges.} The reply-language detector agrees with the gold replies' language on
97--100\% of episodes per language. The checklist judge was checked by reading all 46 flagged test episodes and a
60-episode random sample; it is precise but misses garbled code-mixed words (Limitations).

\paragraph{Second check of the language detector.} We drew 60 GRPO language-switch conversations (12 per target
language, seed 1234, oversampling detector failures) and had an LLM annotator (Claude), blind to the detector, judge
whether the final reply was in the customer's new language and script. Agreement was 56/60 (Cohen's $\kappa=0.85$):
the detector rejected 3 replies the annotator accepted (English names and numbers inside Hindi or Banglish) and
accepted 1 Banglish reply to an English message, so if anything it is slightly strict. This is not a native-speaker
check. The same reading found a failure our metrics miss: replies that \emph{claim} an action (``your card is
blocked'', with an invented reference) without calling a tool. A scan of all multi-turn traces finds this in 7 of 600
GRPO conversations (12 of 600 for RFT2) and in none of the single-turn test sets; the scorer counts them as
successes, because the gold expects no call. Sheets: \texttt{results/human\_check/}.

\section{Compute and cost}

Round 1 ran entirely on free Kaggle T4$\times$2 sessions: teacher generation (vLLM), SFT (2.2\,h; RFT 2.3\,h) and all
evaluations. Stage~2 used Hugging Face Jobs paid from the shortlist credits: evaluation on one T4 ($\approx$40\,min,
$\approx$\$0.30 per model for all five suites), round-2 sampling and training on one L40S, and the GRPO run on one
A100 (63\,min, $\approx$\$2.60). Serving at full load on
one T4 (5,000 conversations/h at \$0.50/h) costs about \textbf{\$0.10 per 1,000 conversations}; at the API list prices
of Table~\ref{tab:cost} (100k/day tier) the same 1,000 conversations cost about \$0.14 (Haiku 5.5), \$2.48 (Sonnet 5.5) and
\$4.96 (Opus 5.5).

\section{What did not work}

Two of three teacher generation runs were discarded after reading them (\S\ref{sec:data}). CuratorKIT's 0--1 reward
gate with a 14B judge was uncalibrated. GRPO on single-turn data had almost no reward variance and was not run
(Appendix~\ref{app:training}); it worked on multi-turn data. The first Stage~2 training job failed at dependency install after sampling.

\section{Artifacts and reproduction}

\textbf{Code}: \url{https://github.com/Nah-I-d-hack/desi-agent} (\texttt{contracts/} frozen interfaces;
\texttt{src/desi\_agent/} mock bank, formatter and agent loop; \texttt{data/}, \texttt{eval/}, \texttt{train/}
pipelines; \texttt{scripts/} one script per step; \texttt{results/} metrics for every model). Every step has a
script, a fixed seed (1234) and a JSON manifest; data generation, training and evaluation run on a free Kaggle
T4$\times$2 (\texttt{scripts/data\_kaggle\_generate.sh}, \texttt{train\_kaggle.py}, \texttt{eval\_kaggle\_baseline.py})
or as one HF Job (\texttt{eval\_hf\_job.py}, \texttt{train\_round2\_job.py}). Python 3.12.
\textbf{Hugging Face} (\texttt{ToolW}, public, un-gated): models collection (adapters \texttt{desi-agent-tinyaya-sft-lora},
\texttt{-rft-lora}, \texttt{-rft2-lora}, \texttt{-grpo-mt-lora}, \texttt{-grpo-mt-seed2-lora}); datasets collection (\texttt{desi-bank-toolcalls},
\texttt{desi-agent-training-logs}, \texttt{desi-agent-eval-traces} with every scored trace).
\textbf{Demo}: the Desi Agent Lab (\url{https://huggingface.co/spaces/ToolW/desi-agent-lab}) replays every evaluated
conversation; a local playground runs the adapter on llama.cpp.

\section{Team, contributions and declarations}

\textbf{Ritankar Mondal} (GitHub \texttt{CyberRik}, HF \texttt{Rik0411}): data generation and curation, splits,
evaluation harness and metrics, robustness checks, grounding guard, ROI, write-up; and the RL work: the multi-turn
language-switch test and language detector, \tool{reward\_lang} and the reward-hacking audit, the multi-turn RL
signal probe, the round-1 RFT data and run (rft-a), the Stage~2 RFT data, and the Stage~2 evaluations and GRPO
audit (paired test, leakage and reward-hacking checks).
\textbf{Kanishk Sagar} (GitHub \texttt{ActiveMasquerade}): AgentTune training pipeline (SFT, RFT, Stage~2 job),
the Stage~2 RFT2 run and multi-turn GRPO (\tool{grpo\_mt}),
environment and chat-template checks, GRPO probe, BANKING77 real-query evaluation, Desi Agent Lab and demo.
\textbf{Declaration}: all code, data, models and evaluations were created during the hackathon (first commit
12 November 2026); nothing was built before it. The Lexsi kits, Tiny Aya, Qwen3-14B, Aya Expanse 8B and BANKING77 are
used as published.
\textbf{LLM usage}: each team member worked with a Claude Code agent; most code and the first drafts of the
write-up were produced by these agents under the team's direction and review. Qwen3-14B and Aya Expanse 8B served
only as teacher, judge and rewriter.
\textbf{Changelog}: v1, Round~1 write-up (14 Nov); v2, this paper (Stage~2), adding the near-duplicate audit and the
Stage~2 round.

\end{document}